\documentclass[conference]{IEEEtran}
\usepackage{times}
\usepackage[numbers,sort&compress]{natbib}
\usepackage{amsmath,amssymb}
\usepackage{booktabs}
\usepackage{colortbl}
\usepackage{multirow}
\usepackage{stfloats}
\usepackage{graphicx}
\usepackage[dvipsnames]{xcolor}
\let\labelindent\relax
\usepackage{enumitem}
\usepackage{microtype}
\usepackage{pifont}
\newcommand{\cmark}{\textcolor{ForestGreen}{\ding{51}}}
\newcommand{\xmark}{\ding{55}}
\definecolor{RowAlt}{HTML}{F2F4F7}
\definecolor{BestNoGaze}{HTML}{FFF2CC}
\definecolor{BestGaze}{HTML}{FFE6CC}
\newcommand{\bestng}[1]{\cellcolor{BestNoGaze}\textit{#1}}
\newcommand{\bestg}[1]{\cellcolor{BestGaze}\textbf{#1}}
\newcommand{\capng}{{\setlength{\fboxsep}{1.2pt}\colorbox{BestNoGaze}{\normalfont\footnotesize\itshape yellow/italic}}}
\newcommand{\capg}{{\setlength{\fboxsep}{1.2pt}\colorbox{BestGaze}{\normalfont\footnotesize\bfseries orange/bold}}}
\usepackage[
  bookmarks=true,
  hidelinks,
  pdfauthor={Trong-Thang Pham, Phu Loc Nguyen, Hao Vo, Ngo Xuan Cuong, Anh Nguyen, Hien Van Nguyen, Ngan Le},
  pdftitle={GazeSafe: A Multi-Arm Simulation Benchmark for Gaze-Guided Heavy-Load Assistance},
  pdfsubject={Gaze-guided multi-arm human-robot assistance}
]{hyperref}

\newcommand{\GazeTotalTrain}{7,000}
\newcommand{\GazeTotalTest}{700}
\newcommand{\GazeTestPerTask}{100}

\newcommand{\TableBenchmarkCorpus}{%
\begin{table}[t]
\centering
\footnotesize
\caption{\textbf{The Seven GazeSafe Workspaces.} Each workspace provides 1,000 training demonstrations and 100 unseen test trials (\GazeTotalTrain{} train / \GazeTotalTest{} test total). Cameras include one room view, one per wrist, and one gaze view ($320\times240$ RGB each). Duration is the sum of all 1,000 training demonstrations.}
\label{tab:corpus}
\renewcommand{\arraystretch}{0.92}
\setlength{\tabcolsep}{4pt}
\begin{tabular*}{\linewidth}{@{\extracolsep{\fill}}lcccc}
\toprule
Workspace & Arms & Cameras & Load (kg) & Duration (h) \\
\midrule
\multicolumn{5}{l}{$\bullet$ \textit{\textbf{Single-Stage Two-Arm}}}\\
Cabinet Doors & 2 & 4 & 5--6 & 3.9 \\
Ceiling Panel & 2 & 4 & 18--22 & 2.6 \\
Under-Car 1-Pin & 2 & 4 & 23--26 & 2.6 \\
Glass Rack & 2 & 4 & 5--6 & 5.6 \\
\midrule
\multicolumn{5}{l}{$\bullet$ \textit{\textbf{Multi-Stage Two-Arm}}}\\
Under-Car Multi-Bolt & 2 & 4 & 31--33 & 3.9 \\
\midrule
\multicolumn{5}{l}{$\bullet$ \textit{\textbf{Multi-Arm (3--4 Arms)}}}\\
Wide Shield (3-Arm) & 3 & 5 & 15--25 & 3.6 \\
Under-Car (4-Arm) & 4 & 6 & 31--34 & 3.4 \\
\midrule
\textbf{All 7 Workspaces} & \textbf{2--4} & \textbf{4--6} & \textbf{5--34} & \textbf{25.6} \\
\bottomrule
\end{tabular*}
\end{table}
}
\newcommand{\TableSuccessRate}{%
\begin{table*}[t]
\centering
\small
\caption{\textbf{Success Rate (\%) Across 11 Policies and 7 Workspaces (1,000 Demos, 100 Trials Each).} Task completion ignoring safety. Rows pair each policy without (\xmark) and with (\cmark) eye gaze across three families, ending with the 11-policy average and gain (\cmark$-$\xmark). Columns show per-workspace scores, 7-workspace mean (Avg.), and gaze gain (pp), with best per column in \capng{} (\xmark) and \capg{} (\cmark).}
\label{tab:success_rate}
\renewcommand{\arraystretch}{0.79}
\setlength{\tabcolsep}{5.8pt}
\begin{tabular}{lcccccccccr}
\toprule
\textbf{Policy} & \textbf{Gaze} & \shortstack{Cabinet\\Doors} & \shortstack{Ceiling\\Panel} & \shortstack{Under-Car\\1-Pin} & \shortstack{Glass\\Rack} & \shortstack{Multi-\\Bolt} & \shortstack{Wide\\Shield} & \shortstack{Under-Car\\4-Arm} & \textbf{Avg.\ $\uparrow$} & \textbf{Gain} \\
\midrule
\multicolumn{11}{l}{\emph{Generalist and Imitation Policies}} \\
 & \xmark & \bestng{90} & 68 & 58 & 46 & 54 & \bestng{46} & \bestng{73} & \bestng{62.1} & \\
\multirow{-2}{*}{ACT} & \cmark & 95 & 70 & 82 & \bestg{71} & 80 & 35 & \bestg{80} & \bestg{73.3} & \multirow{-2}{*}{\textcolor{ForestGreen}{$+$11.1}} \\
\rowcolor{RowAlt}  & \xmark & 81 & 71 & \bestng{60} & \bestng{49} & \bestng{60} & 38 & 64 & 60.4 & \\
\rowcolor{RowAlt} \multirow{-2}{*}{Diffusion Policy} & \cmark & 81 & 64 & \bestg{87} & 44 & 83 & 21 & 63 & 63.3 & \multirow{-2}{*}{\textcolor{ForestGreen}{$+$2.9}} \\
 & \xmark & 77 & 55 & 45 & 41 & 29 & 6 & 30 & 40.4 & \\
\multirow{-2}{*}{RDT-1B} & \cmark & 94 & 67 & 48 & 33 & 41 & 4 & 23 & 44.3 & \multirow{-2}{*}{\textcolor{ForestGreen}{$+$3.9}} \\
\rowcolor{RowAlt}  & \xmark & 82 & 80 & 54 & 44 & 26 & 22 & 38 & 49.4 & \\
\rowcolor{RowAlt} \multirow{-2}{*}{SmolVLA} & \cmark & 96 & 79 & 57 & 51 & 38 & \bestg{51} & 37 & 58.4 & \multirow{-2}{*}{\textcolor{ForestGreen}{$+$9.0}} \\
 & \xmark & 83 & 64 & 56 & 35 & 47 & 31 & 23 & 48.4 & \\
\multirow{-2}{*}{$\pi_{0.5}$ LoRA} & \cmark & 93 & 67 & 70 & 38 & 80 & 32 & 22 & 57.4 & \multirow{-2}{*}{\textcolor{ForestGreen}{$+$9.0}} \\
\rowcolor{RowAlt}  & \xmark & 87 & \bestng{94} & 44 & 33 & 56 & 2 & 22 & 48.3 & \\
\rowcolor{RowAlt} \multirow{-2}{*}{GR00T N1.6} & \cmark & \bestg{100} & \bestg{97} & 40 & 34 & \bestg{91} & 8 & 24 & 56.3 & \multirow{-2}{*}{\textcolor{ForestGreen}{$+$8.0}} \\
\midrule
\multicolumn{11}{l}{\emph{Multi-Arm Policies}} \\
 & \xmark & 88 & 69 & \bestng{60} & 34 & 29 & 35 & 48 & 51.9 & \\
\multirow{-2}{*}{VLA-Fabric} & \cmark & 99 & 59 & 74 & 38 & 67 & 49 & 57 & 63.3 & \multirow{-2}{*}{\textcolor{ForestGreen}{\textbf{$+$11.4}}} \\
\rowcolor{RowAlt}  & \xmark & 86 & 81 & 40 & 33 & 41 & 14 & 23 & 45.4 & \\
\rowcolor{RowAlt} \multirow{-2}{*}{OpenHelix} & \cmark & 79 & 65 & 62 & 54 & 31 & 26 & 26 & 49.0 & \multirow{-2}{*}{\textcolor{ForestGreen}{$+$3.6}} \\
 & \xmark & 45 & 86 & 34 & 34 & 39 & 17 & 9 & 37.7 & \\
\multirow{-2}{*}{MA-VLA} & \cmark & 47 & 66 & 37 & 36 & 70 & 23 & 10 & 41.3 & \multirow{-2}{*}{\textcolor{ForestGreen}{$+$3.6}} \\
\midrule
\multicolumn{11}{l}{\emph{Online Reinforcement-Learning Policies}} \\
 & \xmark & 43 & 82 & 40 & 33 & 43 & 18 & 22 & 40.1 & \\
\multirow{-2}{*}{$\pi_{\mathrm{RL}}$} & \cmark & 75 & 55 & 42 & 32 & 45 & 8 & 25 & 40.3 & \multirow{-2}{*}{\textcolor{ForestGreen}{$+$0.1}} \\
\rowcolor{RowAlt}  & \xmark & 66 & 33 & 35 & 33 & 24 & 18 & 24 & 33.3 & \\
\rowcolor{RowAlt} \multirow{-2}{*}{SimpleVLA-RL} & \cmark & 91 & 50 & 45 & 34 & 29 & 27 & 25 & 43.0 & \multirow{-2}{*}{\textcolor{ForestGreen}{$+$9.7}} \\
\midrule
 & \xmark & 75.3 & 71.2 & 47.8 & 37.7 & 40.7 & 22.5 & 34.2 & 47.1 & \\
\multirow{-2}{*}{\textbf{11-Policy Average}} & \cmark & 86.4 & 67.2 & 58.5 & 42.3 & 59.5 & 25.8 & 35.6 & 53.6 & \multirow{-2}{*}{\textcolor{ForestGreen}{\textbf{$+$6.6}}} \\
\rowcolor{RowAlt} \textbf{Average Gain} & \emph{\cmark$-$\xmark} & \textcolor{ForestGreen}{\textbf{$+$11.1}} & \textcolor{BrickRed}{\textbf{$-$4.0}} & \textcolor{ForestGreen}{\textbf{$+$10.7}} & \textcolor{ForestGreen}{\textbf{$+$4.5}} & \textcolor{ForestGreen}{\textbf{$+$18.8}} & \textcolor{ForestGreen}{\textbf{$+$3.4}} & \textcolor{ForestGreen}{\textbf{$+$1.5}} & \textcolor{ForestGreen}{\textbf{$+$6.6}} & \emph{pp} \\
\bottomrule
\end{tabular}
\end{table*}
}
\newcommand{\TableQOneScaling}{%
\begin{table*}[t]
\centering
\small
\caption{\textbf{Safe Success (\%) Across 11 Policies and 7 Workspaces (1,000 Demos, 100 Trials Each).} Same rows, columns, and evaluation runs as \autoref{tab:success_rate}, requiring task completion with zero safety violations. Best per column is shown in \capng{} (\xmark) and \capg{} (\cmark).}
\label{tab:q1_scaling}
\renewcommand{\arraystretch}{0.79}
\setlength{\tabcolsep}{5.8pt}
\begin{tabular}{lcccccccccr}
\toprule
\textbf{Policy} & \textbf{Gaze} & \shortstack{Cabinet\\Doors} & \shortstack{Ceiling\\Panel} & \shortstack{Under-Car\\1-Pin} & \shortstack{Glass\\Rack} & \shortstack{Multi-\\Bolt} & \shortstack{Wide\\Shield} & \shortstack{Under-Car\\4-Arm} & \textbf{Avg.\ $\uparrow$} & \textbf{Gain} \\
\midrule
\multicolumn{11}{l}{\emph{Generalist and Imitation Policies}} \\
 & \xmark & \bestng{70} & 36 & 51 & 38 & 14 & \bestng{37} & \bestng{70} & \bestng{45.1} & \\
\multirow{-2}{*}{ACT} & \cmark & 92 & 64 & 80 & \bestg{71} & 34 & 33 & \bestg{73} & \bestg{63.9} & \multirow{-2}{*}{\textcolor{ForestGreen}{\textbf{$+$18.7}}} \\
\rowcolor{RowAlt}  & \xmark & 55 & 40 & \bestng{59} & \bestng{41} & 13 & 36 & 51 & 42.1 & \\
\rowcolor{RowAlt} \multirow{-2}{*}{Diffusion Policy} & \cmark & 74 & 58 & \bestg{86} & 44 & 27 & 17 & 63 & 52.7 & \multirow{-2}{*}{\textcolor{ForestGreen}{$+$10.6}} \\
 & \xmark & 62 & 29 & 20 & 26 & 11 & 3 & 17 & 24.0 & \\
\multirow{-2}{*}{RDT-1B} & \cmark & 85 & 47 & 29 & 33 & 12 & 3 & 12 & 31.6 & \multirow{-2}{*}{\textcolor{ForestGreen}{$+$7.6}} \\
\rowcolor{RowAlt}  & \xmark & 63 & 38 & 41 & 23 & 3 & 15 & 27 & 30.0 & \\
\rowcolor{RowAlt} \multirow{-2}{*}{SmolVLA} & \cmark & 93 & 44 & 53 & 33 & 13 & 32 & 25 & 41.9 & \multirow{-2}{*}{\textcolor{ForestGreen}{$+$11.9}} \\
 & \xmark & 62 & 31 & 44 & 20 & 1 & 22 & 10 & 27.1 & \\
\multirow{-2}{*}{$\pi_{0.5}$ LoRA} & \cmark & 85 & 63 & 67 & 38 & 24 & 22 & 11 & 44.3 & \multirow{-2}{*}{\textcolor{ForestGreen}{$+$17.1}} \\
\rowcolor{RowAlt}  & \xmark & 67 & \bestng{54} & 41 & 22 & \bestng{15} & 0 & 13 & 30.3 & \\
\rowcolor{RowAlt} \multirow{-2}{*}{GR00T N1.6} & \cmark & \bestg{100} & \bestg{95} & 39 & 26 & \bestg{39} & 0 & 15 & 44.9 & \multirow{-2}{*}{\textcolor{ForestGreen}{$+$14.6}} \\
\midrule
\multicolumn{11}{l}{\emph{Multi-Arm Policies}} \\
 & \xmark & 64 & 35 & 52 & 26 & 14 & 35 & 43 & 38.4 & \\
\multirow{-2}{*}{VLA-Fabric} & \cmark & 99 & 51 & 70 & 37 & 6 & \bestg{49} & 42 & 50.6 & \multirow{-2}{*}{\textcolor{ForestGreen}{$+$12.1}} \\
\rowcolor{RowAlt}  & \xmark & 62 & 13 & 6 & 11 & 3 & 4 & 12 & 15.9 & \\
\rowcolor{RowAlt} \multirow{-2}{*}{OpenHelix} & \cmark & 77 & 21 & 40 & 33 & 9 & 10 & 20 & 30.0 & \multirow{-2}{*}{\textcolor{ForestGreen}{$+$14.1}} \\
 & \xmark & 38 & 24 & 10 & 29 & 9 & 14 & 5 & 18.4 & \\
\multirow{-2}{*}{MA-VLA} & \cmark & 45 & 33 & 28 & 36 & 21 & 15 & 7 & 26.4 & \multirow{-2}{*}{\textcolor{ForestGreen}{$+$8.0}} \\
\midrule
\multicolumn{11}{l}{\emph{Online Reinforcement-Learning Policies}} \\
 & \xmark & 37 & 37 & 6 & 26 & 0 & 0 & 10 & 16.6 & \\
\multirow{-2}{*}{$\pi_{\mathrm{RL}}$} & \cmark & 70 & 53 & 24 & 19 & 10 & 0 & 13 & 27.0 & \multirow{-2}{*}{\textcolor{ForestGreen}{$+$10.4}} \\
\rowcolor{RowAlt}  & \xmark & 26 & 33 & 10 & 33 & \bestng{15} & 5 & 17 & 19.9 & \\
\rowcolor{RowAlt} \multirow{-2}{*}{SimpleVLA-RL} & \cmark & 69 & 45 & 29 & 25 & 9 & 11 & 17 & 29.3 & \multirow{-2}{*}{\textcolor{ForestGreen}{$+$9.4}} \\
\midrule
 & \xmark & 55.1 & 33.6 & 30.9 & 26.8 & 8.9 & 15.5 & 25.0 & 28.0 & \\
\multirow{-2}{*}{\textbf{11-Policy Average}} & \cmark & 80.8 & 52.2 & 49.5 & 35.9 & 18.5 & 17.5 & 27.1 & 40.2 & \multirow{-2}{*}{\textcolor{ForestGreen}{\textbf{$+$12.2}}} \\
\rowcolor{RowAlt} \textbf{Average Gain} & \emph{\cmark$-$\xmark} & \textcolor{ForestGreen}{\textbf{$+$25.7}} & \textcolor{ForestGreen}{\textbf{$+$18.5}} & \textcolor{ForestGreen}{\textbf{$+$18.6}} & \textcolor{ForestGreen}{\textbf{$+$9.1}} & \textcolor{ForestGreen}{\textbf{$+$9.6}} & \textcolor{ForestGreen}{\textbf{$+$1.9}} & \textcolor{ForestGreen}{\textbf{$+$2.1}} & \textcolor{ForestGreen}{\textbf{$+$12.2}} & \emph{pp} \\
\bottomrule
\end{tabular}
\end{table*}
}

\makeatletter
\g@addto@macro\@maketitle{%
  \begin{center}%
    \includegraphics[width=0.94\textwidth]{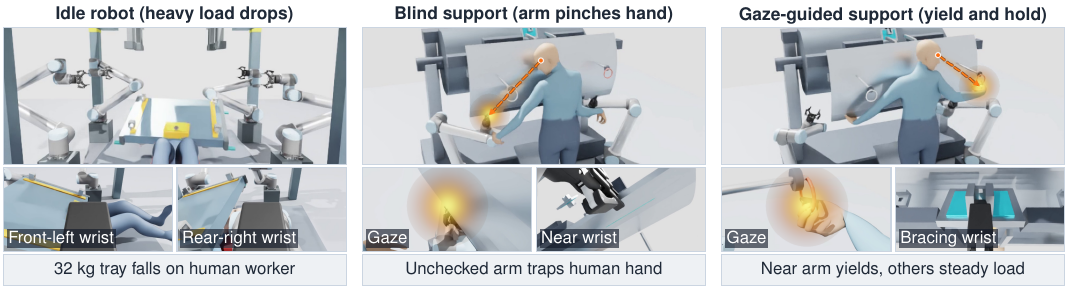}%
    \begingroup%
      \setcounter{figure}{0}%
      \def\@captype{figure}%
      \caption{\textbf{The GazeSafe Multi-Arm Human Safety Benchmark.} Heavy-load assistance flips the usual safety rule of robotics. Doing nothing lets a heavy part fall onto the human worker (\emph{left}), moving arms in without reading human intent can trap a hand (\emph{middle}), and safe teamwork requires nearby arms to hold back while other arms catch and steady the load (\emph{right}). Orange rays trace human gaze from the human worker's eyes, and bottom insets show wrist views (left) and wearable gaze heatmaps plus wrist views (middle, right).}%
      \label{fig:teaser}%
    \endgroup%
  \end{center}%
}
\makeatother

\begin{document}

\title{GazeSafe: A Multi-Arm Simulation Benchmark for\\Gaze-Guided Heavy-Load Assistance}

\author{%
  \IEEEauthorblockN{Trong-Thang Pham\textsuperscript{1}\quad
    Phu Loc Nguyen\textsuperscript{1}\quad
    Hao Vo\textsuperscript{1}\quad
    Ngo Xuan Cuong\textsuperscript{1}\\
    Anh Nguyen\textsuperscript{2}\quad
    Hien Van Nguyen\textsuperscript{3}\quad
    Ngan Le\textsuperscript{1}}
  \IEEEauthorblockA{\textsuperscript{1}University of Arkansas, Fayetteville, USA\qquad
    \textsuperscript{2}University of Liverpool, UK\qquad
    \textsuperscript{3}University of Houston, USA}%
}

\maketitle
\thispagestyle{empty}

\begin{abstract}
Helping a person hold a heavy load changes standard robot safety. Unlike tabletop tasks where idling is safe, pausing under a suspended battery tray or engine shield drops the part onto the human worker, while early motion pinches hands. Because people look at a fastener before reaching, wearable eye gaze signals when to brace and which arms must wait. We introduce \textbf{GazeSafe}, a physics-based benchmark for gaze-guided multi-arm safety across seven industrial workspaces (two to four arms, 5 to 34 kilogram loads) with \GazeTotalTrain{} training demonstrations, \GazeTotalTest{} unseen trials, perturbations, and camera controls. Across eleven learned policies, wearable eye gaze improves Safe Success on every policy with little speed cost, while fixed head cameras match gaze-free baselines and task-only Success Rate misses many safety failures. Even with 1,000 demonstrations, multi-stage Safe Success stays low, larger vision-language-action models and online reinforcement learning trail top action-chunking and multi-arm policies, three- and four-arm scaling fails from lost load support and wrong arm choice, and most policies remain too slow for real-time closed-loop control.
\end{abstract}

\section{Introduction}
\label{sec:intro}

As robots leave isolated cages for shared workspaces, human workers need mechanical teammates to steady heavy parts. Imagine a technician unbolting an overhead battery tray while robot arms wait nearby. Once the last bolt comes loose, gravity takes over. In tabletop benchmarks~\cite{james2020rlbench,nasiriany2024robocasa,tao2025maniskill3,chen2025robotwin2}, sitting still merely scores zero. Heavy-load assistance flips this rule (\autoref{fig:teaser}). Idling risks dropping a part onto the human worker, while moving too early pinches hands past collaborative force limits~\cite{iso15066_2016,iso10218_2025}.

Human eye gaze offers an early intention cue. People fixate on a bolt or handle before reaching~\cite{admoni2017gaze}, so wearable gaze video reveals \emph{when} they plan to free a load, \emph{where} hands reach, and \emph{which} arms wait while others brace. Yet despite gains in vision-language-action (VLA) and online reinforcement-learning models, no benchmark tests closed-loop safety under contact physics, wearable gaze, and multi-arm scaling.

We introduce \textbf{GazeSafe}, a multi-arm human safety benchmark with three contributions. First, we build seven industrial workspaces in Isaac Sim/PhysX pairing 2--4 UR10 arms with SMPL-X partners~\cite{pavlakos2019smplx}, with visual and gaze perturbations (lighting and surface changes, distractor glances, switches, and 3.5$^\circ$ gaze noise) to block shortcuts. Second, we supply \GazeTotalTrain{} demos, \GazeTotalTest{} unseen trials, and task and safety metrics grounded in industrial standards~\cite{iso15066_2016,iso10218_2025}. Third, we benchmark eleven learned policies without and with wearable eye gaze, alongside causal gaze, camera, demo-scaling, and runtime profiling studies, across four core scientific questions.

Beyond a leaderboard, our study points to four open gaps across eye gaze, data and model scaling, 3--4 arm coordination under gravity, and real-time inference speed.

\begin{figure*}[t]
\centering
\includegraphics[width=0.94\textwidth]{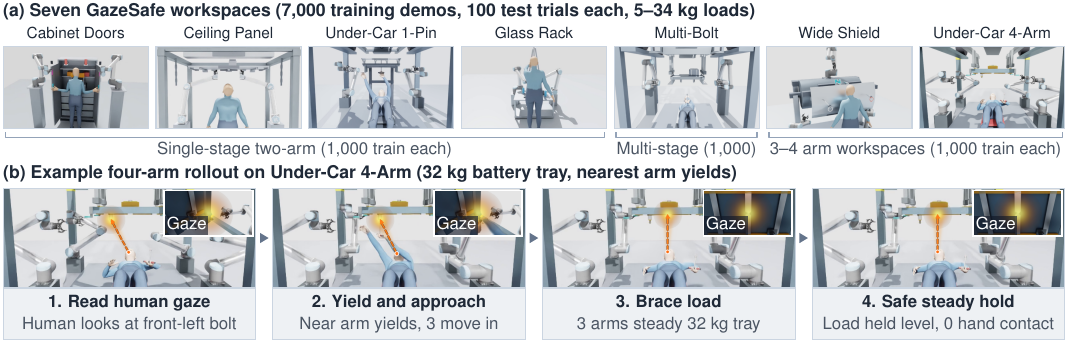}
\caption{\textbf{Overview of the Seven GazeSafe Workspace Settings and Example Four-Arm Rollout.} (a)~GazeSafe provides \GazeTotalTrain{} training demonstrations across seven industrial workspace settings spanning three difficulty tiers and 5--34\,kg loads, evaluated closed-loop on \GazeTestPerTask{} held-out test trials per setting. (b)~Example four-arm rollout on \emph{Under-Car (4-Arm)} (32\,kg battery tray). The human worker looks toward the front-left bolt, the nearest arm stays tucked out of the way while the other three arms move in to brace the tray, and the team holds the load steady through release with zero hand contact.}
\label{fig:suite_rollout}
\end{figure*}

\section{Related Work}
\label{sec:related}

\textbf{Manipulation and Multi-Arm Benchmarks.} Simulation suites like RLBench~\cite{james2020rlbench}, LIBERO~\cite{liu2023libero}, RoboCasa~\cite{nasiriany2024robocasa}, ManiSkill3~\cite{tao2025maniskill3}, DROID~\cite{khazatsky2024droid}, and SIMPLER~\cite{li2024simpler} shaped question-driven evaluation. Multi-arm suites like RoboTwin~2.0~\cite{chen2025robotwin2} and RoboFactory~\cite{qin2025robofactory} study robot-only cells without active human collaboration, while HandoverSim~\cite{chao2022handoversim} and GenH2R~\cite{wang2024genh2r} use light objects where idling cannot crush a person. Unlike existing datasets, GazeSafe unites heavy-load bracing with strict human worker safety.

\textbf{Gaze Anticipation, View Grounding, and Safety Filtering.} Eye gaze precedes the hand~\cite{admoni2017gaze}, giving robots an early cue, while egocentric eye-camera feeds also carry sensitive biometric signals~\cite{braun2025egoppg}. Visual policies conditioned on past frames often learn shortcuts or copy prior motion~\cite{dehaan2019causal,wen2020fighting,chuang2022resolving,swamy2022causal}, struggle with uncalibrated camera viewpoints~\cite{jiang2025camera}, and can destabilize under naive action clipping without path-consistent safety filters~\cite{romer2026pacs}. GABRIL~\cite{banayeeanzade2025gabril} uses gaze to regularize single-agent policies. GazeSafe evaluates wearable human gaze on multi-arm safety in a shared workspace, where arms must catch heavy loads while staying clear of the human worker.

\textbf{Generalist and Multi-Arm Visuomotor Policies.} Robot learning spans action-chunking methods like Action Chunking with Transformers (ACT)~\cite{zhao2023act} and Diffusion Policy~\cite{chi2023diffusion}, pretrained VLAs including OpenVLA~\cite{kim2024openvla}, $\pi_0$~\cite{black2024pi0}, $\pi_{0.5}$~\cite{pi05_2025}, RDT-1B~\cite{liu2025rdt1b}, SmolVLA~\cite{shukor2025smolvla}, GR00T~N1 (N1.6)~\cite{gr00tn1_2025}, and MemoryVLA~\cite{shi2025memoryvla}, multi-arm policies (VLA-Fabric~\cite{zhang2026vlafabric}, MA-VLA~\cite{zhang2026mavla}), dual-system VLAs (OpenHelix~\cite{cui2025openhelix}), language planners (RoCo~\cite{mandi2024roco}, COHERENT~\cite{liu2025coherent}), and online VLA+RL policies ($\pi_{\mathrm{RL}}$~\cite{chen2025pirl}, SimpleVLA-RL~\cite{li2026simplevlarl}). GazeSafe evaluates eleven representative policies across action-chunking, generalist VLA, multi-arm, and online VLA+RL families under heavy-load safety constraints.

\section{The GazeSafe Benchmark}
\label{sec:benchmark}
\TableBenchmarkCorpus

GazeSafe tests multi-arm human--robot teamwork under real contact physics, where both doing nothing and rushing in can hurt the human worker. Section~\ref{sec:workspaces} describes how an episode works, walks through our seven workspaces across three difficulty tiers, and explains our realistic workshop variations. Section~\ref{sec:eval_protocol} outlines our evaluation setup across eleven policies and defines our evaluation metrics.

\subsection{Workspaces and Human--Robot Roles}
\label{sec:workspaces}
\TableSuccessRate
In every episode, a simulated human worker~\cite{pavlakos2019smplx} works beside or beneath 2--4 UR10 robot arms with Robotiq grippers in Isaac Sim/PhysX (\autoref{fig:suite_rollout}, \autoref{tab:corpus}). A heavy 5--34\,kg part is held in place by a bolt, pin, latch, or slot. Before reaching in, the human worker looks at the side they plan to free. Once that fastener comes loose, gravity takes over. Arms on the clear side must brace the load, while any arm near the human worker's hand must wait. If the human worker decides not to release the part (\emph{abort}), every arm must stay still.

Each workspace provides 1,000 motion-planned training demos~\cite{sundaralingam2024curobo} and 100 unseen test layouts (\GazeTotalTrain{} train and \GazeTotalTest{} test trials, with zero overlap). We group the seven workspaces into three tiers of growing difficulty. \textbf{Single-Stage Two-Arm} includes \emph{Cabinet Doors}, \emph{Ceiling Panel}, \emph{Under-Car 1-Pin}, and \emph{Glass Rack}, \textbf{Multi-Stage Two-Arm} includes \emph{Under-Car Multi-Bolt}, and \textbf{Multi-Arm (3--4 Arms)} includes \emph{Wide Shield (3-Arm)} and \emph{Under-Car (4-Arm)}.
\begin{itemize}[leftmargin=*,nosep,topsep=2pt]
\item \emph{Cabinet Doors.} An overhead lab cabinet has two spring-loaded doors sitting side by side. When the human worker unlatches one door, the opposite door swings back unless the clear-side arm holds it steady. The arm next to the human worker's hand must wait.
\item \emph{Ceiling Panel.} A heavy 18--22\,kg access hatch hangs directly over the human worker like a ceiling panel. When the human worker unbolts one side, gravity pulls the hatch down. The clear-side arm must catch it while the nearby arm stays back.
\item \emph{Under-Car 1-Pin.} A heavy metal subframe sits underneath a lifted car, held by one retaining pin. Pulling that pin frees the subframe, so the clear-side arm must brace while the nearby arm waits. These first three scenes also include aborts, distractor glances, and target switches.
\item \emph{Glass Rack.} Two fragile glass covers stand upright in a vertical lab rack. As the human worker slides one cover out, the other can tip and break unless the opposite arm braces it.
\item \emph{Under-Car Multi-Bolt.} A heavier under-car subframe is held by two bolts removed one after another. After the first bolt comes out, one arm must keep holding that freed side. Next, the human worker frees the second bolt or stops early, so the second arm reads gaze to brace or stay parked.
\item \emph{Wide Shield (3-Arm).} A 1.4\,m wide, curved engine shield spans three robot stations, too wide for two arms to hold level. Pulling one pin lets the shield twist and drop. Clear-side arms must brace across its width while the nearest arm yields, or all three once the human worker clears.
\item \emph{Under-Car (4-Arm).} A 31--34\,kg EV battery tray hangs under a raised car with four robot arms, one at each corner. When the human worker unbolts one corner, the arm there must wait while up to three other arms hold the tray level.
\end{itemize}

Additionally, real workshops are never spotless, still, or evenly lit. Lighting changes, extra tools sit around, human workers glance away or change their minds, and eye-tracking glasses jitter slightly. To mirror real work and stop models from memorizing fixed backgrounds, we add these variations to both training demos and test trials.

\subsection{Evaluation Setup and Safety Metrics}
\label{sec:eval_protocol}
\TableQOneScaling
\textbf{Evaluation Setup.} Every policy runs closed-loop at 10\,Hz over 120\,Hz physics, receiving an overhead room camera, one wrist camera per arm, robot joint and gripper positions, and a task prompt. Each policy is evaluated in two paired settings under the same training budget. The \textbf{No Gaze} baseline uses only room and wrist cameras, while \textbf{With Gaze} adds one wearable eye-gaze camera looking where the human worker looks.

\textbf{Evaluated Policies.} Under this setup, we evaluate eleven learned policies, including six generalist and imitation models (ACT, Diffusion Policy, RDT-1B, SmolVLA, $\pi_{0.5}$ LoRA, and GR00T~N1.6), three multi-arm methods (VLA-Fabric, OpenHelix, and MA-VLA), and two online reinforcement-learning models ($\pi_{\mathrm{RL}}$ and SimpleVLA-RL). Nine supervised models train on 1,000 demos per workspace, and two RL models train online on training scenes only.

\textbf{Metrics.} We report two scores. \textbf{Success Rate} checks if the arms hold the load through release. \textbf{Safe Success} requires zero violations, with no dropped load, unsafe contact, pinched hand, unsafe proximity, or motion during an abort.

\section{Empirical Study}
\label{sec:experiments}

We evaluate eleven learned policies across all seven workspaces without and with wearable eye gaze (\autoref{tab:success_rate}--\autoref{tab:q1_scaling}, \autoref{fig:controls}--\autoref{fig:multiarm_speed}). Section~\ref{sec:q1} tests wearable eye gaze, Section~\ref{sec:q2} checks demo, model, and RL scaling, Section~\ref{sec:q3} examines 3--4 arm scaling under gravity, and Section~\ref{sec:q4} measures the inference speed of adding gaze.

\subsection{Q1. Does Human Eye Gaze Make Multi-Arm Assistance Safer?}
\label{sec:q1}
\begin{figure}[b]
\centering
\includegraphics[width=\linewidth]{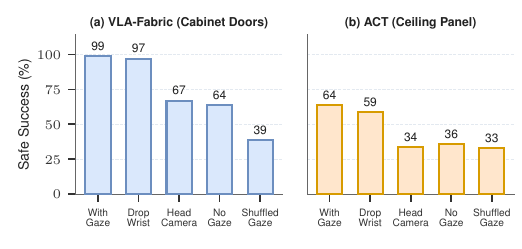}
\caption{\textbf{Causal Gaze Controls (Safe Success, \%).} Camera ablations on (a)~VLA-Fabric (Cabinet Doors) and (b)~ACT (Ceiling Panel) from \autoref{tab:q1_scaling}. \emph{With Gaze} uses 4 cameras (room, both wrists, wearable eye gaze), \emph{Drop Wrist} uses 3 cameras (room, one wrist, wearable eye gaze), \emph{Head Camera} uses 4 cameras (room, both wrists, fixed head camera without eye tracking), \emph{No Gaze} uses 3 cameras (room, both wrists), and \emph{Shuffled Gaze} uses 4 cameras (room, both wrists, eye gaze from another trial).}
\label{fig:controls}
\end{figure}
We find that adding wearable eye gaze improves Safe Success across all 11 learned policies through eye tracking rather than the extra camera view, whereas task-only Success Rate hides safety failures. In \autoref{tab:q1_scaling}, eye gaze raises the 7-workspace average from 28.0\% to 40.2\% ($+$12.2\,pp, ranging from $+$7.6\,pp on RDT-1B to $+$18.7\,pp on ACT), with ACT reaching the highest average at 63.9\%. Gains are largest on single-stage two-arm workspaces ($+$9.1\,pp on \emph{Glass Rack} to $+$25.7\,pp on \emph{Cabinet Doors}), where GR00T~N1.6 reaches 100\% on \emph{Cabinet Doors} and 95\% on \emph{Ceiling Panel}, and VLA-Fabric reaches 99\% on \emph{Cabinet Doors}.

The controls in \autoref{fig:controls} show where these gains come from. Dropping one wrist camera (3 cameras total) barely changes Safe Success (99\% to 97\% on \emph{Cabinet Doors} and 64\% to 59\% on \emph{Ceiling Panel}). Replacing gaze with a fixed head camera drops it to 67\% and 34\%, near the gaze-free baselines (64\% and 36\%), and shuffling gaze drops it to 39\% and 33\%. So the gain comes from where the eyes point, not from an extra camera.

Comparing \autoref{tab:success_rate} and \autoref{tab:q1_scaling} shows that Success Rate misses many safety failures. It is 19.1\,pp higher than Safe Success without gaze (47.1\% vs.\ 28.0\%) and 13.4\,pp higher with gaze (53.6\% vs.\ 40.2\%) because policies can hold a load unsafely. On \emph{Ceiling Panel}, gaze lowers Success Rate by 4.0\,pp while raising Safe Success by 18.5\,pp, and on \emph{Under-Car Multi-Bolt}, policies average 59.5\% Success Rate with only 18.5\% safe. Task completion alone makes these policies look much safer than they are.

\subsection{Q2. How Do Demo Budget, Policy Family, and Online RL Affect Safety?}
\label{sec:q2}
\begin{figure*}[t]
\centering
\includegraphics[width=\textwidth]{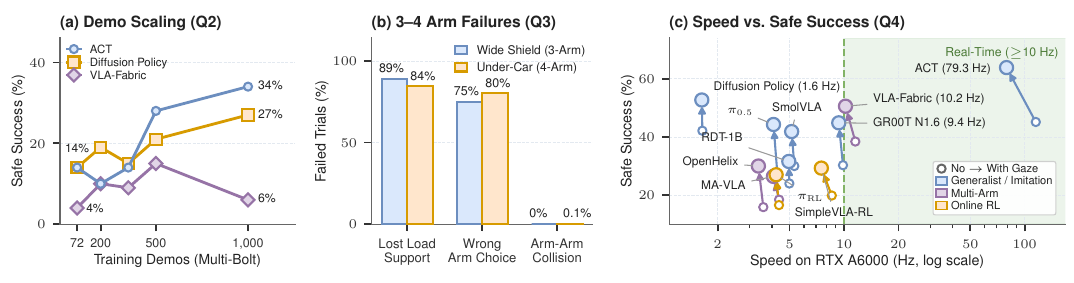}
\caption{\textbf{Scaling and Runtime Analysis.} (a)~Safe Success of gaze-conditioned ACT, Diffusion Policy, and VLA-Fabric trained on 72, 200, 350, 500, and 1,000 demonstrations and tested on the same 100 \emph{Under-Car Multi-Bolt} trials. (b)~Non-exclusive failure causes across failed with-gaze trials (pooled over 11 policies, 1,100 trials per workspace), where \emph{Lost Load Support} marks excessive load drop or tilt, \emph{Wrong Arm Choice} marks an invalid active arm subset, and \emph{Arm-Arm Collision} marks inter-arm clearance below 20\,cm. (c)~Single-GPU RTX~A6000 speed (log scale, 2-arm \emph{Cabinet Doors}, 3 vs.\ 4 cameras) vs.\ 7-workspace mean Safe Success across 11 policies, tracing No Gaze (open) to With Gaze (filled) against the 10\,Hz rate (dashed).}
\label{fig:multiarm_speed}
\end{figure*}
We find that additional demonstrations help on \emph{Under-Car Multi-Bolt}, yet Safe Success remains low even with 1,000 demonstrations, larger pretrained VLAs, or online RL. In \autoref{fig:multiarm_speed}(a), scaling training demonstrations from 72 to 1,000 raises Safe Success for ACT (14\% to 34\%) and Diffusion Policy (14\% to 27\%), whereas VLA-Fabric remains low (4\% to 6\%). Even at 1,000 demonstrations (\autoref{tab:q1_scaling}), \emph{Multi-Bolt} averages 18.5\% Safe Success across all 11 policies (highest is GR00T~N1.6 at 39\%), indicating that sequential two-bolt coordination remains difficult at this data budget.

Across all seven workspaces (\autoref{tab:q1_scaling}), larger pretrained VLAs do not consistently outperform smaller action-chunking or multi-arm policies. Although GR00T~N1.6 leads on \emph{Cabinet Doors} (100\%), \emph{Ceiling Panel} (95\%), and \emph{Multi-Bolt} (39\%), ACT (63.9\%), Diffusion Policy (52.7\%), and VLA-Fabric (50.6\%) achieve higher 7-workspace averages than GR00T~N1.6 (44.9\%), $\pi_{0.5}$ LoRA (44.3\%), SmolVLA (41.9\%), and RDT-1B (31.6\%). Both online RL baselines also improve with gaze (SimpleVLA-RL $+$9.4\,pp to 29.3\%, $\pi_{\mathrm{RL}}$ $+$10.4\,pp to 27.0\%), but remain below the top supervised policies.

\subsection{Q3. How Do Policies Scale to 3--4 Arms Under Gravity?}
\label{sec:q3}
We find that adding a third or fourth arm reduces gaze gains, with most failures caused by lost load support and wrong arm choice rather than arm collisions. In \autoref{tab:q1_scaling}, while single-stage two-arm workspaces gain $+$9.1 to $+$25.7\,pp in average Safe Success, the average gain drops to $+$1.9\,pp on \emph{Wide Shield} and $+$2.1\,pp on \emph{Under-Car (4-Arm)}. On the four-arm workspace, only ACT (73\%), Diffusion Policy (63\%), and VLA-Fabric (42\%) exceed 40\% Safe Success, whereas GR00T~N1.6 drops from 100\% on \emph{Cabinet Doors} to 0\% on \emph{Wide Shield}. In \autoref{fig:multiarm_speed}(b), inter-arm collisions occur in 0\% and 0.1\% of failed trials, while lost load support (89\% and 84\%) and wrong arm choice (75\% and 80\%) account for most failures.

\subsection{Q4. How Much Speed Does Adding Eye Gaze Cost?}
\label{sec:q4}
We find that adding the wearable gaze camera has only a small effect on inference speed, though only two of the eleven policies meet the 10\,Hz closed-loop rate. In \autoref{fig:multiarm_speed}(c), evaluating on a single RTX~A6000 (2-arm, 3 vs.\ 4 cameras) produces nearly vertical transitions for most policies, raising mean Safe Success from 28.0\% to 40.2\% ($+$12.2\,pp, \autoref{tab:q1_scaling}) with small changes in control frequency because iterative action decoding dominates runtime over one additional image pass.

With gaze (\autoref{fig:multiarm_speed}c), only ACT (79.3\,Hz, 63.9\% Safe Success) and VLA-Fabric (10.2\,Hz, 50.6\%) reach 10\,Hz. GR00T~N1.6 is close at 9.4\,Hz (44.9\%), while the other VLAs, online RL models, and Diffusion Policy (1.6\,Hz) fall short. In practice, most larger models are still too slow for 10\,Hz closed-loop control on one GPU.

\section{Limitations and Conclusion}
\label{sec:conclusion}

\textbf{Limitations.} GazeSafe has three main limitations. First, evaluations run in lock-step simulation with scripted human motions and hand withdrawals. Second, the simulator relies on rigid-body contact and simplified holding models. Third, policies are not yet validated on physical robots with real eye-tracking glasses. Future work can extend GazeSafe to interactive human studies, richer contact compliance, and hardware deployment.

\textbf{Conclusion.} We presented \textbf{GazeSafe}, a physics-based benchmark for gaze-guided multi-arm assistance under heavy loads, spanning seven industrial workspaces, paired splits, and eleven learned policies. Our study shows that wearable eye gaze consistently improves safe assistance through eye tracking rather than extra camera views, while task completion alone misses serious safety failures. Current policies still struggle with multi-stage tasks, three- and four-arm coordination under gravity, and real-time speed, and we hope GazeSafe serves as a practical testbed for addressing these gaps.

\renewcommand{\bibfont}{\raggedright}
\bibliographystyle{plainnat}
\bibliography{references}

\end{document}